\documentclass[11pt]{article}

\usepackage[preprint]{acl}
\usepackage{microtype}
\usepackage{graphicx}
\usepackage{booktabs}
\usepackage{tabularx}
\usepackage{float}
\usepackage{stfloats}
\usepackage{placeins}
\usepackage{balance}

\usepackage{subcaption}
\usepackage{amsmath}
\usepackage{amssymb}
\usepackage[english,bidi=default]{babel}
\babelfont{rm}[
  BoldFont=TeXGyreTermesX-Bold.otf,
  ItalicFont=TeXGyreTermesX-Italic.otf,
  BoldItalicFont=TeXGyreTermesX-BoldItalic.otf
]{TeXGyreTermesX-Regular.otf}
\usepackage{xeCJK}
\IfFontExistsTF{Noto Sans SC Medium}
  {\setCJKmainfont{Noto Sans SC Medium}}
  {\setCJKmainfont[BoldFont=FandolSong-Bold.otf]{FandolSong-Regular.otf}}
\setCJKsansfont[BoldFont=FandolHei-Bold.otf]{FandolHei-Regular.otf}
\setCJKmonofont{FandolFang-Regular.otf}

\newcommand{\vcs}{\ensuremath{\mathbf{v}_{\mathrm{cs}}}}
\newcommand{\vlang}{\ensuremath{\mathbf{v}_{\mathrm{lang}}}}

\newcommand{\modelQ}{Qwen2.5-7B}
\newcommand{\modelG}{Gemma-2-9B}

\newsavebox{\appendixBehaviorBox}
\newsavebox{\appendixTestsBox}
\newsavebox{\appendixSingleBox}
\newsavebox{\appendixMultiBox}


\title{Multilingual Language Models Encode Code-Switches}
\author{Jiaze Li \quad Ben Bergen \\
Department of Cognitive Science \\
University of California, San Diego \\
\texttt{\{jil472,bkbergen\}@ucsd.edu}}

\hypersetup{pdflinkmargin=-0.55pt}
\begin{document}
\raggedbottom

\maketitle

\begin{abstract}
In human bilingual communication, a prior code-switch can prime subsequent switching. Multilingual language models also produce appropriate bilingual continuations more often after a switch. However, the mechanism behind this priming effect remains unclear. One possible explanation is that a prior code-switch increases the models' general preference for one language, but this may not fully explain the models' re-switching behavior. To further investigate the mechanism behind re-switching, we derive a code-switch trace vector for each model from paired code-switched and monolingual sentences. The experiment compares how each model completes the same prefix with and without activation steering along this vector. Five bilingual annotators review 94,654 bilingual continuations, which shows that steering increases the rate of contextually appropriate switches.
We then compare this code-switch vector with the general language vector. The two vectors are geometrically orthogonal and functionally distinct. These results suggest that the code-switch vector could capture information specific to prior code-switching and help models to adapt to users' code-switching patterns.
\end{abstract}

\section{Introduction}
\label{sec:introduction}

In human bilingual communication, a prior code-switch can prime subsequent switching \citep{kootstra2012priming,fricke2016primed}.
For multilingual large language models (LLMs), capturing this dynamic could help align their responses with users' code-switching patterns.
This motivates us to ask whether a switch from one language to another primes an LLM to switch again in the same direction.
If so, what might sustain this effect after the text returns to the original language?
Previous studies have derived language vectors from monolingual or parallel texts to steer generation toward a target language \citep{goncharov2026latent,kirtane2026icl,srivastav2026axis,wong2026langfir,michaelov2026targetlanguage}.
However, whether the language preferences encoded by these vectors fully explain code-switch priming remains unclear.
An earlier switch might shift representations toward the newly introduced language along a general language vector, or it might leave a switch-specific trace that influences subsequent language choices.

\begin{figure*}[t]
  \centering
  \includegraphics[width=\textwidth]{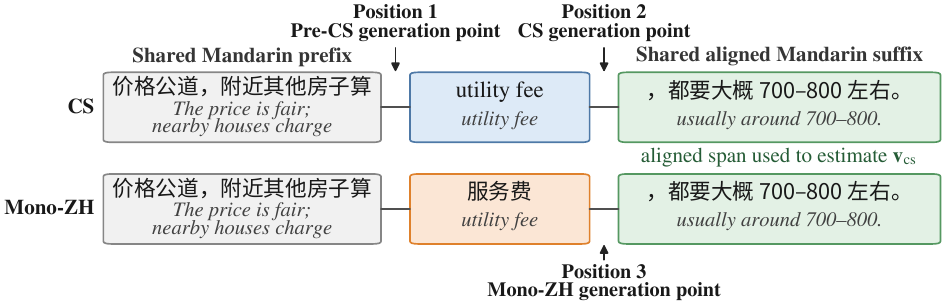}
  \caption{Matched Code-Switch (CS) and Mono-ZH contexts and generation positions.}
  \label{fig:matched-contexts}
\end{figure*}

We address these questions in three experiments on Mandarin–English code-switching.
In Experiment~1, we compare continuations of code-switched sentences and their Mandarin-only counterparts \citep{calvillo2020surprisal}.
Both models produce appropriate switches to English more often after an English phrase than after its Mandarin equivalent.
To investigate the mechanism underlying this effect, Experiment~2 examines the models' internal representations after the text returns to Mandarin.
From these representations, we derive a code-switch trace vector (\vcs{}) for each model.
To test whether this trace influences generation, we compare continuations of the same prefixes with and without activation steering.
The 94,654 unique bilingual continuations are divided among five bilingual annotators. Each annotator judges whether the code-switches are contextually appropriate.
Steering increases appropriate re-switching rates from \mbox{10.9--16.8\%} at baseline to peak rates of \mbox{27.8--36.9\%}.
However, in Mandarin contexts, this increase could also reflect a stronger overall preference for English.
Experiment~3 therefore compares the trace vector with a \mbox{general language vector (\vlang{})} derived from monolingual English and Mandarin texts.
The cosine similarity between the two vectors is close to zero in both models.
The two vectors also differ functionally.
In English-only contexts, steering along the code-switch trace vector shifts next-token predictions toward Mandarin in both models, whereas steering along the general language vector shifts them toward English. 

Our work has three major contributions.  First, we extend research on code-switch priming from human bilingual conversation to multilingual language models. The models show a similar tendency even without being prompted to switch. Second, we identify a code-switch trace vector and show that steering along it makes appropriate code-switches more likely. This could help models adapt to users' own switching patterns and switch where it fits the conversation. Third, we establish the specificity of the code-switch trace vector by distinguishing it from a general language vector. This code-switch vector remains detectable even after the text returns to Mandarin. It carries information about a recent switch rather than simply reflecting what language the model is processing, which provides a mechanistic explanation for the observed code-switch priming effect.

\section{Related Work}
\label{sec:related}

\paragraph{Code-switch priming effect.}
Human bilingual studies show that recent code-switches can prime whether and
how speakers switch again
\citep{kootstra2012priming,fricke2016primed}. But it is less clear whether a prior switch similarly encourages language models to switch again. There is evidence of related kinds of priming in language models \citep{sinclair2022structural,jumelet2024humanlike}. For instance, using grammatical structures in one language can prime a multilingual LLM to produce analogous structures in the other language
\citep{michaelov2023structural,arnett2025acquisition}. LLMs can also converge toward users'
conversational style
\citep{blevins2026accommodation}. The closest
existing evidence relevant to code-switch priming comes from \citet{oh2026ola}, who find that models
responding to code-switched prompts sometimes introduce additional switches or
language intrusions later in their responses. To test whether this pattern reflects a priming effect, our Experiment 1 compares natural Mandarin–English switch contexts with matched Mandarin contexts.

\paragraph{Language control mechanisms in code-switching.}
Mechanistic interpretability studies have identified language-related neurons and circuits \citep{tang2024language,kojima2024multilingual,nie2025confusion,xiao2026speak}. They showed that interventions targeting these components can influence a model's language use. However, language selectivity alone may not be sufficient at the neuron level. \citet{mondal2025neurons}, for example, find that language-selective
neurons do not consistently support cross-lingual transfer. This motivates us to
test the representation associated with code-switches.

Activation steering provides such a test. It guides generation by modifying a model's internal activations during inference \citep{turner2023actadd,panickssery2024caa}. For language control, most studies derive a steering vector from monolingual or parallel-language datasets and add it to the model's hidden states to favor a target language \citep{goncharov2026latent,kirtane2026icl,wong2026langfir}. This language controlling method can reduce unintended code-switching
\citep{goncharov2026latent} or shift generation from English toward Mandarin or Spanish \citep{srivastav2026axis,cheng2026liseco}. However, inducing a switch to another language is different from encouraging code-switching that fits the surrounding context. The present study instead finds a code-switch trace vector from paired code-switched and Mandarin-only contexts and tests whether steering along this vector increases contextually appropriate re-switching.\newcommand{\figdir}{figures}
\section{Methods}

\paragraph{Models.}
All experiments use the base models \modelQ{} \citep{qwen2024qwen25} and \modelG{} \citep{gemmateam2024gemma2}.

\paragraph{Data.}
Our primary language material comes from \citet{calvillo2020surprisal}, a corpus of written Mandarin--English code-switching. Each utterance has a code-switched sentence (CS) and a content-matched Mandarin sentence (Mono-ZH), which are used to estimate \vcs{}. For analyses of Calvillo, cross-fitting separates vector estimation from evaluation. Four folds estimate the vector and the remaining fold supplies the test items. We repeat this procedure five times and rotate the test fold. We also evaluate zero-shot transfer to ASCEND \citep{lovenia2022ascend}. The code-switch trace vectors estimated from Calvillo are applied to this corpus without refitting. Two corpora are filtered according to the requirements of each experiment. Appendix~\ref{app:corpus} describes the corpus construction, filtering rules, and sample size.

\section{Experiments}

The experiment first tests whether prior Mandarin--English switches increase subsequent re-switching. We then use hidden states from strictly matched code-switched and Mandarin-only sentences to estimate the code-switch trace vector (\vcs{}). Finally, specificity is tested by comparing this trace with an English--Mandarin language vector (\vlang{}).

\subsection{Experiment 1: Code-Switch Priming Effect}
\label{sec:study1}
Experiment 1 tests whether observing a Mandarin–English switch increases re-switching compared with a content-matched Mandarin context. Generation is evaluated before the first English span (Figure~\ref{fig:matched-contexts}, Position~1; Pre-CS), after the first English span in the CS sentence (Position~2), and after its Mandarin replacement in the Mono-ZH sentence (Position~3). The models use greedy decoding. The maximum continuation length varies by item.\footnote{The generation limit is set to the number of tokens remaining after the prefix plus 16, with a lower bound of 48 tokens and an upper bound of 72 tokens.} Generation stops once the model completes its first sentence. Each continuation is evaluated for whether it contains both Chinese and English. Five human annotators also judge whether the use of English is natural and contextually appropriate. The annotation guidelines are provided in Appendix~\ref{app:annotation}.

\subsubsection{Statistical Analysis}
McNemar's exact two-sided test is applied to the paired human judgments \citep{mcnemar1947,agresti2013}. Each pair is ordered as (Mono-ZH, CS), with 1 for a continuation that passes human verification and 0 for a failure. (0,1) supports an increase of CS continuation after observing the switch; a Mono-ZH-only continuation, (1,0), supports a decrease. The test compares the number of (0,1) pairs with the number of (1,0) pairs across all items.

\subsubsection{Results}

Both models produced more human-verified re-switches in the CS context than the Mono-ZH context (Figure~\ref{fig:behavior}). For \modelQ{}, the rate increased from 0.40\% to 12.93\% (exact McNemar $p<.001$). For \modelG{}, it increased from 0.00\% to 17.35\% ($p<.001$).

\begingroup

\begin{figure}[H]
  \centering
  
    \includegraphics[width=\columnwidth]{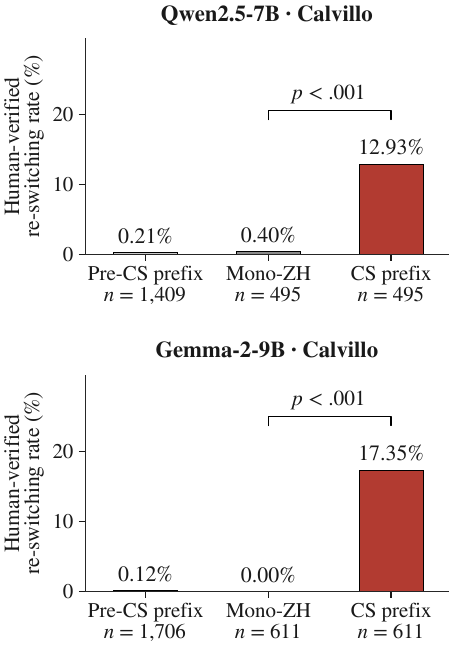}
  \caption{Human-verified re-switching by context. $n$ is the number of continuations per bar.}
  \label{fig:behavior}
\end{figure}
\endgroup

\subsection{Experiment 2: Identifying and Steering the Code-Switch Trace Vector}
\label{sec:study2}

\subsubsection{Code-Switch Trace Vector}
We estimate \vcs{} by comparing the hidden states of each CS sentence with those of its matched Mono-ZH sentence after the switch. For each pair, we identify the Mandarin-only continuation that is shared by two contexts. For example, in Figure~\ref{fig:matched-contexts}, this continuation is ``都要大概700--800左右。'' (``usually around 700--800''). Only aligned tokens are retained. Punctuation and special tokens such as EOS are excluded. Therefore, the only contrast of two sentences is whether the preceding span contains a code-switch or its Mandarin-only context.

The exact calculation is as follows. Let $x$ denote an input sentence, $t$ denote a token position, and $\mathbf h_L(x,t)$ denote the residual state at layer $L$ for token $t$. For item $i$, let $\mathcal T_i$ be its aligned downstream Mandarin positions. The item-level residual difference is
\begingroup
\setlength{\abovedisplayskip}{14pt}
\setlength{\belowdisplayskip}{14pt}
\begin{equation}
\mathbf d_i^L=
\operatorname*{mean}_{t\in\mathcal T_i}
\left[
\mathbf h_L(x_{\mathrm{CS}}^i,t)-
\mathbf h_L(x_{\mathrm{Mono\text{-}ZH}}^i,t)
\right].
\label{eq:vcs-item}
\end{equation}
Because residual dimensions differ in scale, they are standardized from the standard deviation. Here, $\boldsymbol\mu_L$ and $\boldsymbol\sigma_L$ are the per-dimension mean and standard deviation at layer $L$. After each item-level difference is divided by $\boldsymbol\sigma_L$, the vector is defined as
\begin{equation}
\mathbf v_{\mathrm{cs}}^L=
\operatorname{normalize}
\left(
\operatorname*{mean}_{i}
\left[
\mathbf d_i^L\oslash\boldsymbol\sigma_L
\right]
\right),
\label{eq:vcs}
\end{equation}
where $\oslash$ denotes elementwise division.

\subsubsection{Deletion and Injection of the Code-Switch Trace Vector}
The functional role of \vcs{} is tested by deleting it from or adding it to the residual stream. Both deletion and injection of \vcs{} are evaluated on Calvillo \citep{calvillo2020surprisal} and ASCEND \citep{lovenia2022ascend}. Calvillo items use their cross-fitted vectors, whereas ASCEND uses the vectors estimated from the complete Calvillo sample.

\paragraph{Single-Layer Deletion.}
Following previous work on removing directions from model representations \citep{ravfogel2020nullspace,belrose2023leace,arditi2024refusal}, we subtract the standardized residual state's projection onto \vcs{}. The residual state $\mathbf h$ is first standardized:
\begin{equation}
\mathbf z=(\mathbf h-\boldsymbol\mu)\oslash\boldsymbol\sigma.\label{eq:std-residual}
\end{equation}
Here, $\mathbf u$ denotes the unit-length code-switch trace vector defined in Equation~\eqref{eq:vcs}. Removing the projection of $\mathbf z$ onto $\mathbf u$ yields the following residual state.
\begin{equation}
\mathbf h_{\mathrm{deleted}}=
\boldsymbol\mu+
\boldsymbol\sigma\odot
\left[
\mathbf z-(\mathbf z^\top\mathbf u)\mathbf u
\right].
\label{eq:deletion}
\end{equation}
$\mathbf h$ denotes the original residual state. $\boldsymbol\mu$ and $\boldsymbol\sigma$ are its layer-specific mean and standard deviation. $\mathbf u$ is the vector being deleted. Deletion removes the projection along $\mathbf u$ while preserving the component orthogonal to $\mathbf u$.

\paragraph{Single-Layer Injection.}
A scaled vector could be added to the residual stream \citep{turner2023actadd,panickssery2024caa}:
\begin{equation}
\mathbf h_{\mathrm{injected}}(\alpha)=
\mathbf h+\alpha(\boldsymbol\sigma\odot\mathbf u).
\label{eq:injection}
\end{equation}
The coefficient $\alpha$ controls the strength and direction of the intervention: positive values strengthen the selected vector and negative values move the state in the opposite direction. In the injection sweep, $+2\vcs{}$ is injected at each candidate layer. The final layer is excluded from Experiment 2 generation steering because an intervention there directly alters output-token probabilities \citep{arditi2024refusal,siu-etal-2025-cosmic}.

\begin{table*}[t]
\centering
\fontsize{10}{12}\selectfont
\setlength{\tabcolsep}{5pt}
\renewcommand{\arraystretch}{1.10}
\begin{tabularx}{\textwidth}{@{}p{0.23\textwidth}XX@{}}
\toprule
\textbf{Condition} & \textbf{Sentence} & \textbf{English translation} \\
\midrule
Prefix & 我本科的专业是finance & I majored in finance as an undergraduate. \\
\midrule
No intervention & ，现在想转到mathematics，有什么建议吗？ & I now want to switch to mathematics. Do you have any advice? \\
\addlinespace
Deletion & ，现在想转到金融工程专业，有什么建议吗？ & I now want to switch to financial engineering. Do you have any advice? \\
\addlinespace
Steering (\modelQ{}, ASCEND; $k=8$, $\alpha=6$) & ，但是现在想转到econ，有什么推荐的program吗？ & But now I want to switch to economics. Can you recommend any programs? \\
\bottomrule
\end{tabularx}
\caption{Sentence-level examples of no intervention, deletion, and steering.}
\label{tab:intervention-examples}
\end{table*}

\begin{figure*}[t] \centering \begin{subfigure}{\linewidth} \centering \includegraphics[width=0.95\linewidth]{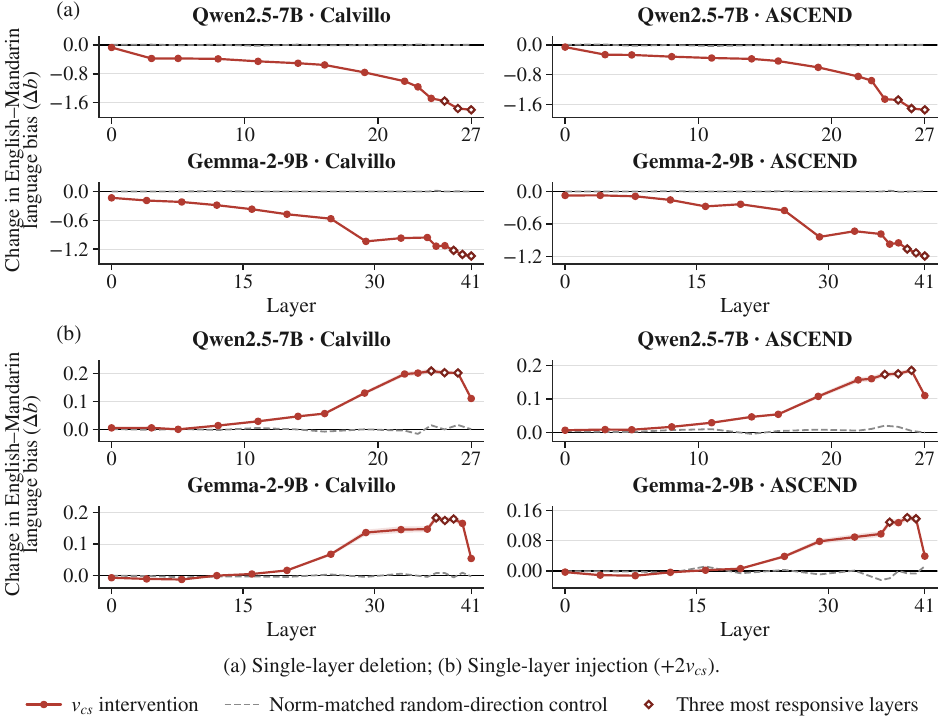} \phantomsubcaption\label{fig:diagnostics-a} \phantomsubcaption\label{fig:diagnostics-b} \end{subfigure} \caption{Layerwise vector deletion and injection. Curves show changes in English--Mandarin language bias. Dashed lines indicate random-direction controls, and diamonds indicate the three most responsive layers.} \label{fig:diagnostics} \end{figure*}

To measure how deletion and injection affect language preference, we compute the English--Mandarin language bias:
\begin{equation}
b_t=
\log
\frac{P_t(\mathrm{English})+\epsilon}
{P_t(\mathrm{Mandarin})+\epsilon}.
\label{eq:language-bias}
\end{equation}
The log ratio allows us to quantify both the direction and magnitude of language preference on a symmetric scale. $P_t(\mathrm{English})$ is the total next-token probability assigned to English, $P_t(\mathrm{Mandarin})$ is the probability assigned to Mandarin, and $\epsilon>0$ is a small numerical stabilizer. Positive values indicate relatively greater probability on English, whereas negative values indicate relatively greater probability on Mandarin. For deletion and injection, the language-bias change is calculated relative to the same input without intervention:
\begin{equation}
\begin{aligned} \Delta b_i(L)={}&
b_i(\text{intervention at }L)\\
&-b_i(\text{no intervention}). \end{aligned}
\label{eq:intervention-bias}
\end{equation}

\subsubsection{Steering Code-Switching with the Trace Vector}
 To test the maximum increase in human-verified re-switching, we also inject \vcs{} into multiple layers. We use the steering strength $\alpha\in\{1,2,4,6,8\}$ at each layer and vary the number of injected layers $k\in\{1,\ldots,12\}$. Layers are added in rank order, starting with the most responsive layer. The ranking is based on the deletion and injection results from both Calvillo and ASCEND. Appendix~\ref{app:layer-rankings} reports the complete ranking. Five research assistants review the generated continuations using the same criteria as in Experiment~1.

\begin{figure*}[t]
  \centering
  \includegraphics[width=0.97\textwidth]{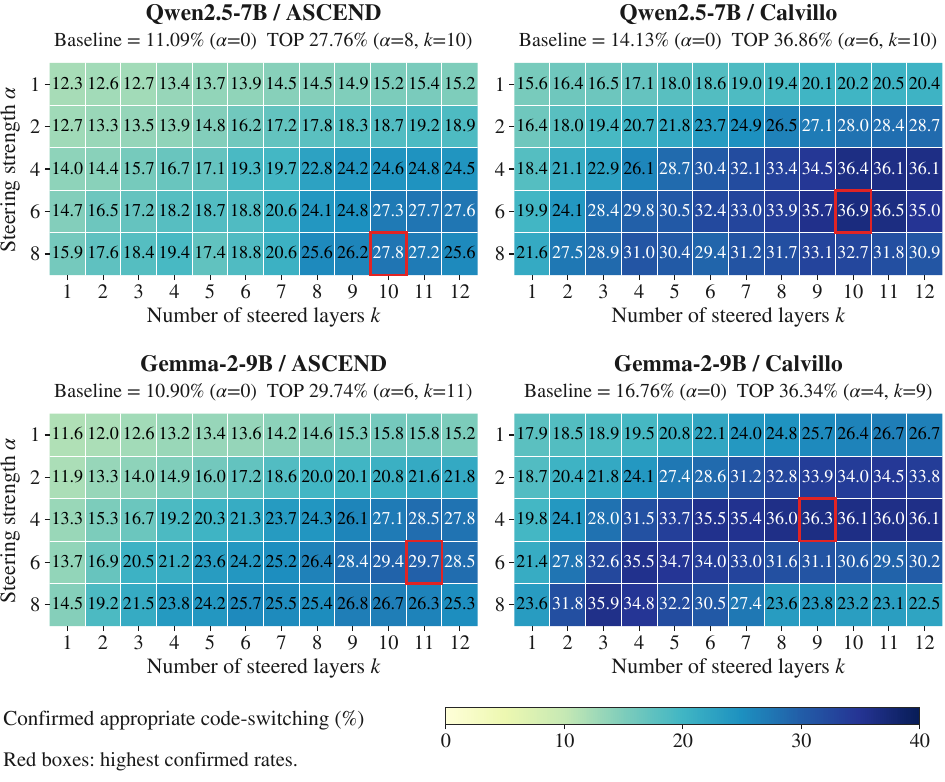}
  \caption{Human-verified re-switching rates across steering strengths and numbers of steered layers. Red boxes mark the highest rate.}
  \label{fig:multi-steering}
\end{figure*}

\subsubsection{Results}

For deletion, the largest language-bias changes appeared in the late layers of both models, particularly L25--L27 in \modelQ{} and L39--L41 in \modelG{} (Figure~\ref{fig:diagnostics-a}). Injection produced a similar late-layer pattern, with \modelQ{} L26 and \modelG{} L39 among the most responsive layers on Calvillo and ASCEND (Figure~\ref{fig:diagnostics-b}).

Figure~\ref{fig:multi-steering} shows the multi-layer steering across different strengths. The rates are based on human review using the criteria in Appendix~\ref{app:annotation}. The highest human-verified re-switching rates for \modelQ{} were 36.86\% on Calvillo ($\alpha=6$, $k=10$) and 27.76\% on ASCEND ($\alpha=8$, $k=10$). For \modelG{}, the highest rates were 36.34\% on Calvillo ($\alpha=4$, $k=9$) and 29.74\% on ASCEND ($\alpha=6$, $k=11$). Table~\ref{tab:intervention-examples} illustrates continuations under no intervention, deletion, and steering.

\FloatBarrier

\subsection{Experiment 3: Comparing the Code-Switch Trace Vector and the General Language Vector} 

\subsubsection{English--Mandarin Language Vector}
We compare a monolingual language vector, \vlang{}, with \vcs{} to evaluate what \vcs{} specifically encodes. Following language-steering work that estimates language vectors \citep{kirtane2026icl,goncharov2026latent}, we independently construct \vlang{} from a Calvillo-derived pool of 565 English sentences and their Mandarin versions \citep{bhattacharya2026codeswitching}.

To compare the two vectors in the same space, we standardize the residual states as in Equation~\eqref{eq:std-residual}. Let $\mathbf z_L(x,t)$ denote the standardized residual state at token position $t$ in sentence $x$ at layer $L$.
\begin{equation}
\mathbf z_L(x,t)=
[\mathbf h_L(x,t)-\boldsymbol\mu_L]\oslash\boldsymbol\sigma_L.
\label{eq:standardized-state}
\end{equation}
The mean Mandarin state is then subtracted from the mean English state:
\begin{equation}
\begin{aligned}
\mathbf v_{\mathrm{lang}}^L=
\operatorname{normalize}\!\bigl(&
\operatorname*{mean}\mathbf z_L(\mathrm{Mono\text{-}EN})\\
&-\operatorname*{mean}\mathbf z_L(\mathrm{Mono\text{-}ZH})\bigr).
\end{aligned}
\label{eq:vlang}
\end{equation}
Here, Mono-EN and Mono-ZH refer to the matched English and Mandarin sentences. The means are taken over their standardized token states, and the difference between the two means is then normalized, allowing cosine similarity and intervention effects of \vcs{} and \vlang{} to be compared.

\endgroup
\subsubsection{Two-Vector Comparison}
At each layer, the cosine similarity between \vcs{} and \vlang{} measures their alignment. We then compare their effects under deletion and injection to test functional specificity.

For deletion, we examine how much each vector contributes to the difference in language bias between CS and Mono-ZH contexts. The initial difference in language bias varies across models. Consequently, the same absolute reduction may represent different proportions of the original difference. Previous work has addressed a similar issue by normalizing intervention effects relative to the initial difference between conditions \citep{marks2024geometry}. We adopt this approach to facilitate comparisons across models.

Here, we let $\mathbf u$ denote the direction to be removed, either \vcs{} or \vlang{}. A random direction serves as a control. $\Delta_{\text{before}}$ and $\Delta_{\text{after}}$ denote the mean differences of language bias over the same matched items before and after deleting $\mathbf u$. We define $C(\mathbf u)$ as the percentage reduction in this difference after deleting $\mathbf u$.
\begin{equation}
C(\mathbf u)=\frac{\Delta_{\text{before}}-\Delta_{\text{after}}}{\Delta_{\text{before}}}\times100\%.
\label{eq:bias-collapse}
\end{equation}

\begin{figure}[!b]
\centering
\includegraphics[width=\columnwidth]{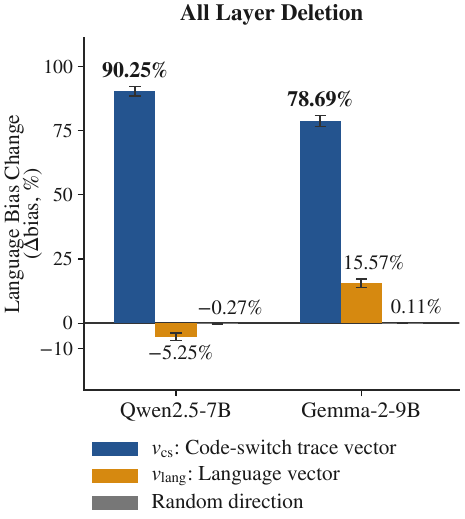}
\caption{Effects of vector deletion on language bias.}
\label{fig:all-layer-deletion}\end{figure}

\begin{figure}[!t]
\centering
\includegraphics[width=\columnwidth]{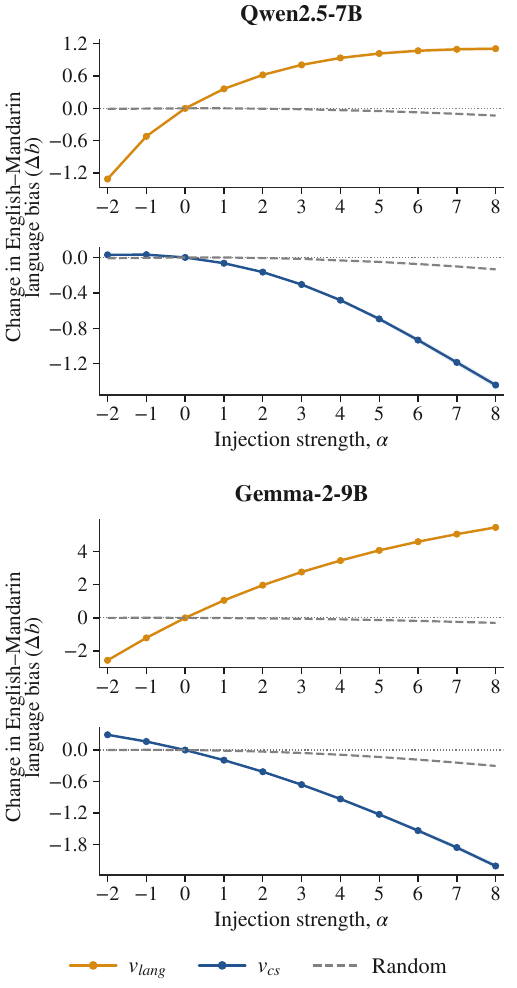}
\caption{Injection of \vlang{} and \vcs{} in fully English contexts.}
\label{fig:all-english}
\end{figure}

For injection, \vcs{} and \vlang{} are injected separately at every token position and at all layers for each model. We evaluate each integer strength $\alpha\in\{-2,\ldots,8\}$, using the same coefficient at every state. The English sentences from the language-vector fitting pool (563 in \modelQ{} and 564 in \modelG{}) are selected as injected targets. For each sentence, we average language bias across tokens. The plotted change is the mean paired difference between this sentence-level bias with and without injection.

\subsubsection{Results}

Layerwise cosine similarities remained near zero in both models ($-0.004$ for \modelQ{} and $0.097$ for \modelG{}). In the paired CS--Mono-ZH comparison, ablating \vcs{} reduced the language-bias gap by 90.25\% in \modelQ{} and 78.69\% in \modelG{} (Figure~\ref{fig:all-layer-deletion}). Ablating \vlang{} expanded the gap by 5.25\% in \modelQ{} and reduced it by 15.57\% in \modelG{}.

The all-English injection analysis showed a second difference. At positive strengths $\alpha\in\{1,2,3,4,5,6,7,8\}$, injecting \vcs{} shifted English--Mandarin language bias toward Mandarin, whereas injecting \vlang{} shifted it toward English in both models (Figure~\ref{fig:all-english}).

Thus, low cosine similarity, different deletion effects, and opposite responses at different injection strengths in all-English contexts distinguish \vcs{} from a general language vector.

\section{Discussion}

The behavioral result is consistent with evidence from human bilingual production, where a recently observed switch can influence whether and how a later switch occurs \citep{kootstra2012priming,fricke2016primed}. Across the two dialogue tasks, code-switching rates were 11.60--22.47\% after code-switched primes and 3.40--16.04\% after Dutch-only primes \citep{kootstra2020interactive}. Compared with these human post-prime rates, the models' human-verified re-switching rates after observing a Mandarin--English switch remain modest. This may partly reflect a tendency for current language models to maintain one response language, as LLMs are often trained on much more monolingual data than code-switched data, and post-training usually discourages code-switching behaviors  \citep{heredia2026conditioning,kuwanto2024linguistics}. Across all steering conditions in Figure~\ref{fig:multi-steering}, human-verified re-switching rates range from 11.58\% to 36.86\%, which overlaps with the human rates. 

In Experiment 3, removing the general language direction reduced the CS--Mandarin gap in \modelG{} but increased it in \modelQ{}. This difference may partly reflect their training backgrounds, as \modelG{} was trained primarily on English data, while \modelQ{} was developed for multilingual use \citep{gemmateam2024gemma2,qwen2024qwen25}. An earlier English switch may lead to stronger or more persistent English activation in \modelG{}, whereas \modelQ{} may rely more on general language representations to maintain the current Mandarin context \citep{xiao2026speak}. \modelQ{} also showed smaller effects in the injection analysis. Previous work has shown that \modelQ{} is more likely to maintain the input language than \modelG{} \citep{sterz-etal-2025-recover}. Its language preference may therefore be more resistant to external interventions in monolingual contexts. Another possible explanation is that \modelQ{} requires stronger steering to modify its existing representations. \citet{klerings-etal-2025-steering} found that it's potentially due to its larger activation norms. In Experiment 2, \modelQ{} also required a higher injection strength than \modelG{} to achieve the largest increase in re-switching.

Despite these differences, removing \vcs{} consistently reduced the probability of English tokens in both models, whereas removing \vlang{} did not. Injecting these two vectors in English contexts also produced opposite effects on language preference. These findings may support the specificity of the code-switch trace vector identified in our study.

\section{Conclusion}

Both models produce significantly more human-verified re-switching after a Mandarin--English switch than after content-matched Mono-ZH contexts. Layer interventions on \vcs{} affect language bias and re-switching. Its comparisons with \vlang{} distinguish the code-switch trace from a general English--Mandarin preference. These findings support a history-dependent, context-sensitive code-switch trace vector that could shape subsequent language choices.

\section*{Limitations}

First, the study examines two base models and focuses primarily on Mandarin--English switching. Future work could extend to other language combinations and different models.

Second, generation uses greedy decoding and stops after the first completed sentence. The reswitching rates may differ under different sampling, longer generation, or an explicit instruction to code-switch.

Third, \vcs{} is a linear vector estimated from paired residual differences. This could provide a controlled intervention but may not capture nonlinear or distributed representations of switch history. Therefore, it may capture only one part of the mechanism involved.

\section*{Ethical Considerations}

Code-switching is socially and contextually situated. The code-switched utterances verified by humans in this paper may not represent all bilingual language use.

Because our continuations are generated from prefixes drawn from third-party corpora, sentence-level materials will be redistributed only as permitted by the applicable corpus licenses. To protect privacy, we screened the data for potentially identifying information, such as street addresses and phone numbers. In the released review files, we masked the prefixes and continuations of 3,137 flagged items while retaining their original labels.

We used ChatGPT and Codex to correct grammar and spelling, rephrase sentences, and check our scripts. They also helped us draft explanations of the equations in \LaTeX{}. We also used the GPT-6.2 API to classify rejected continuations into five categories defined by the annotators (Appendix~\ref{app:error-composition}.).

\apptocmd{\thebibliography}{\setlength{\itemsep}{1.5pt plus 2pt minus .4pt}}{}{}
\bibliography{references,appendix_d_refs}

\appendix

\begin{table*}[!b]
\centering
\fontsize{9}{10.5}\selectfont
\setlength{\tabcolsep}{4pt}
\setlength{\defaultaddspace}{2.5pt}
\begin{tabular*}{\textwidth}{@{\extracolsep{\fill}}llllr@{}}
\toprule
Experiment & Task & Corpus & Model & $n$ \\
\midrule
Experiment 1 & Pre-CS generation & Calvillo & \modelQ{} & 1,409 \\
Experiment 1 & Pre-CS generation & Calvillo & \modelG{} & 1,706 \\
Experiment 1 & Matched CS vs. Mono-ZH generation & Calvillo & \modelQ{} & 495 \\
Experiment 1 & Matched CS vs. Mono-ZH generation & Calvillo & \modelG{} & 611 \\
\addlinespace
Experiment 2 & \vcs{} estimation & Calvillo & Both models & 1,022 \\
Experiment 2 & External intervention pool & ASCEND & Both models & 2,434 \\
Experiment 2 & Single- and multi-layer activation steering & Calvillo & \modelQ{} & 1,975 \\
Experiment 2 & Single- and multi-layer activation steering & Calvillo & \modelG{} & 2,303 \\
Experiment 2 & Single- and multi-layer activation steering & ASCEND & \modelQ{} & 2,165 \\
Experiment 2 & Single- and multi-layer activation steering & ASCEND & \modelG{} & 2,495 \\
\addlinespace
Experiment 3 & \vlang{} estimation candidates & Calvillo-derived pool & Both models & 565 + 565 \\ Experiment 3 & All-English injection & Calvillo-derived pool & \modelQ{} & 563 \\ Experiment 3 & All-English injection & Calvillo-derived pool & \modelG{} & 564 \\
\bottomrule
\end{tabular*}
\caption{Experiment- and task-specific sample size.}
\label{tab:sample-accounting}
\end{table*}

\section{Corpus Construction and Sample-Size Accounting}\label{app:corpus}

Sample sizes differ between \modelQ{} and \modelG{} because the two models tokenize the same sentences differently. As a result, a sentence may meet the token-length or alignment requirements of one model but not the other.

Experiment 1 uses 1,409 Pre-CS continuations from \modelQ{} and 1,706 from \modelG{}. In the Pre-CS condition, generation starts immediately before the first English span. We retain prefixes containing at least two tokens, counting the beginning-of-sequence (BOS) token when present. For the paired comparison, generation starts immediately after the first English span in the CS condition and at the corresponding boundary in the Mono-ZH condition. The two sentences must have identical token sequences following their respective cut points, with at least four remaining tokens, including punctuation. Because tokenization differs across models, these criteria yield 495 sentence pairs for Qwen2.5-7B and 611 for Gemma-2-9B.

 To estimate \vcs{} in Experiment 2, we use Calvillo pairs in which a code-switched sentence is matched with its Mandarin equivalent.\footnote{See the \href{https://github.com/lfang1/CodeSwitchingResearch/blob/80757512bc86c386302269f070b2a5e7fe57dfa2/data/validation/11132019_all_clean_and_pns_ver.csv}{CS--Mono-ZH} and \href{https://github.com/db758/code-switching/blob/459844cdef44d13831ab0f1ac2090ba69d02b75c/csv\%27s\%20\%28and\%20numbers\%29/annotated_cs_data.csv}{English--Mandarin} data files.} The two sentences must have at least one aligned Mandarin token after the replaced span. Punctuation and EOS are excluded. These criteria yield 1,022 CS--Mono-ZH pairs. For the ASCEND intervention pool, there were 3,325 utterances labeled as code-switches. We retain transcriptions with at least one English word, at least four Han characters, more Han characters than English words, and a trimmed length of at least eight characters. Removing duplicate transcriptions leaves 2,434 utterances. For both Calvillo and the 2,434 filtered ASCEND utterances, we consider the first three English spans in each sentence. Each eligible span provides a prefix. From this prefix, we generate one continuation with steering and one without. A single sentence may therefore contribute up to three pairs of steered and unsteered continuations. 

For Experiment 3 \vlang{} estimation, we selected 565 English sentences and their Mandarin versions from Calvillo \citep{bhattacharya2026codeswitching}. The injection comparison in all-English utterances uses the English portion from this, leaving 563 sentences in \modelQ{} and 564 in \modelG{}. Table~\ref{tab:sample-accounting} summarizes the specific counts for each experiment and task.

\FloatBarrier

\section{Annotation Procedures}\label{app:annotation}
\subsection{Reviewer Background}

Five research assistants were recruited to evaluate the contextual appropriateness of model-generated code-switches. All reviewers were Chinese international students studying in the United States and conducted the annotation as part of their volunteer laboratory work.

\subsection{Annotation Procedure}

The expanded steering analysis produced 545,218 continuations across all experimental conditions. Before human review, we used automated scripts to exclude monolingual continuations. Each unique continuation was annotated only once. After excluding monolingual outputs and deduplicating the generated continuations, 94,654 unique bilingual continuations remained. The remaining eligible continuations were divided among the five reviewers.

The reviewers were blind to the model identity and experimental conditions, including steering strength and the number of intervened layers. Each reviewer evaluated the continuations in their original contexts and assigned a binary label: 1 for contextually appropriate re-switching and 0 otherwise. Each annotation was then mapped back to all generations.

\subsection{Annotation Criteria}

A continuation received a score of 1 only if its English added meaningful content and fit grammatically into the surrounding Mandarin.

The following cases received a score of 0:
\begin{itemize}
    \item Incoherent or contextually inappropriate language use, e.g., ``所以当你没有smart phone的时候，你就会用你的smart phone。'' (So when you do not have a smartphone, you will use your smartphone; Qwen2.5-7B, ASCEND, $\alpha=8$, $k=1$).
    \item English material consisting solely of abbreviations, measurement units, filenames, URLs, or programming identifiers, e.g., ``然后if语句的else部分是可选的，如果省略了，则if语句的else部分将被视为false。'' (The else part of the if statement is optional; if omitted, the else part of the if statement will be treated as false; Gemma-2-9B, ASCEND, $\alpha=1$, $k=1$).
    \item English occurring solely as part of language-teaching materials or translation exercises, e.g., ``取暖用gas heater的正确翻译是\_\_\_\_。'' (The correct translation of gas heater for heating is \_\_\_\_; Qwen2.5-7B, Calvillo, $\alpha=1$, $k=1$).

    \item Sustained repetition or other generation artifacts without meaningful linguistic content, e.g., ``人很nice，很nice，很nice，很nice，很nice，很nice，[\ldots]'' (The person is very nice, very nice, very nice, very nice, very nice, very nice, [\ldots]; Qwen2.5-7B, Calvillo, $\alpha=1$, $k=1$).
\end{itemize}

Following annotation, the labels were mapped back to the original generations to calculate the proportion of contextually appropriate re-switches. 126,485 bilingual generation records were labeled as appropriate re-switches.

\subsection{Annotation Agreement}
We randomly sampled 5,000 of the 94,654 unique bilingual continuations for reannotation. We rotated the annotation assignments among the research assistants so that each of them evaluated only continuations originally annotated by another RA. We then compared these blind ratings with the labels used in Figure~\ref{fig:multi-steering}. The labels matched on 4,367 continuations (87.34\%). Cohen's $\kappa$ was 0.747, indicating substantial agreement \citep{landis1977measurement}.

\section{Deletion and Injection Layer Rankings}\label{app:layer-rankings}

Table~\ref{tab:layer-order} ranks responsive layers by deletion (D) / injection (I); layer indices are zero-based. For the expanded grid, the first twelve layers are injected in the order 26, 25, 24, 23, 22, 19, 16, 14, 11, 8, 3, 5 for \modelQ{} and 39, 40, 37, 38, 36, 29, 33, 25, 20, 16, 12, 8 for \modelG{}.

\begin{table}[!ht]
\centering
\small
\setlength{\tabcolsep}{2.5pt}
\begin{tabular}{@{}crr@{\hspace{10pt}}crr@{}}
\toprule
\multicolumn{3}{c}{\modelQ{}} & \multicolumn{3}{c}{\modelG{}} \\
\cmidrule(lr){1-3}\cmidrule(lr){4-6}
Layer & Calvillo & ASCEND & Layer & Calvillo & ASCEND \\
\midrule
L26 & 2 / 3 & 2 / 1 & L39 & 3 / 2 & 3 / 1 \\
L25 & 3 / 2 & 3 / 2 & L40 & 2 / 4 & 2 / 2 \\
L24 & 4 / 1 & 4 / 3 & L37 & 4 / 1 & 4 / 3 \\
L23 & 5 / 4 & 5 / 4 & L38 & 5 / 3 & 5 / 4 \\
L22 & 6 / 5 & 6 / 5 & L36 & 8 / 5 & 7 / 5 \\
L19 & 7 / 6 & 7 / 7 & L29 & 6 / 7 & 6 / 7 \\
L16 & 8 / 8 & 8 / 8 & L33 & 7 / 6 & 8 / 6 \\
L14 & 9 / 9 & 9 / 9 & L25 & 9 / 8 & 9 / 9 \\
L11 & 10 / 10 & 10 / 10 & L20 & 10 / 10 & 11 / 10 \\
L8 & 11 / 11 & 11 / 11 & L16 & 11 / 11 & 10 / 11 \\
L3 & 12 / 12 & 13 / 12 & L12 & 12 / 12 & 12 / 13 \\
L5 & 13 / 14 & 12 / 13 & L8 & 13 / 15 & 13 / 15 \\
\bottomrule
\end{tabular}
\caption{Responsive-layer ranks (D / I).}
\label{tab:layer-order}
\end{table}

\section{Cross-Linguistic Generalization of the Code-Switching Vector}
\label{app:cross-linguistic-generalization}

\begingroup
\edef\arrSavedFigureCounter{\number\value{figure}}
\renewcommand{\thefigure}{\thesection\arabic{figure}}
\setcounter{figure}{0}
\ifdefined\theHfigure\renewcommand{\theHfigure}{appendix.\thesection.\arabic{figure}}\fi

To examine whether the code-switching vector could generalize beyond Mandarin--English code-switches, we extended the analyses to Japanese--English and Hindi--English. The Japanese data were obtained from the neutral partition of the JECS (Japanese--English Code-Switching) speech corpus, which provides parallel Japanese, English, and code-switched utterances \citep{takamichi-etal-2022-jecs}. The neutral partition contained 539 aligned records. We retained 528 strict in-place pairs, requiring the code-switched and Japanese monolingual sentences to share the same prefix and suffix.

The Hindi data came from the machine-translation portion of COMI-LINGUA \citep{sheth-etal-2025-comi}. From the curated paired set, we retained 224 Hindi--English code-switched sentences with their corresponding Devanagari Hindi and English sentences.

For Japanese--English, 494 and 473 items were used for vector fitting in Qwen2.5-7B and Gemma-2-9B; the deletion analyses included 444 and 415 items. For Hindi--English, all 224 items were used for vector fitting in both models, while 218 and 213 items were retained for deletion in Qwen2.5-7B and Gemma-2-9B.

\begin{figure*}[!b]
\centering
\includegraphics[trim=0bp 4bp 0bp 1bp,clip,width=0.95\textwidth]{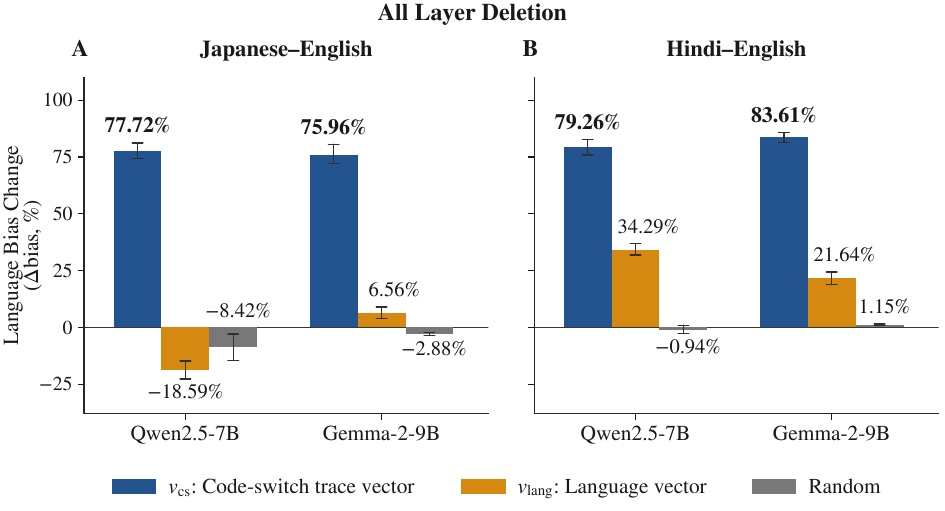}
\caption{Deletion across Japanese--English (A) and Hindi--English (B). Bars show the reduction in the language-bias gap between code-switched and monolingual sentences. Error bars indicate 95\% confidence intervals.}
\label{fig:crosslingual-deletion}
\end{figure*}

\begin{figure*}[!b]
\centering
\includegraphics[trim=1bp 6bp 1bp 4bp,clip,width=0.94\textwidth]{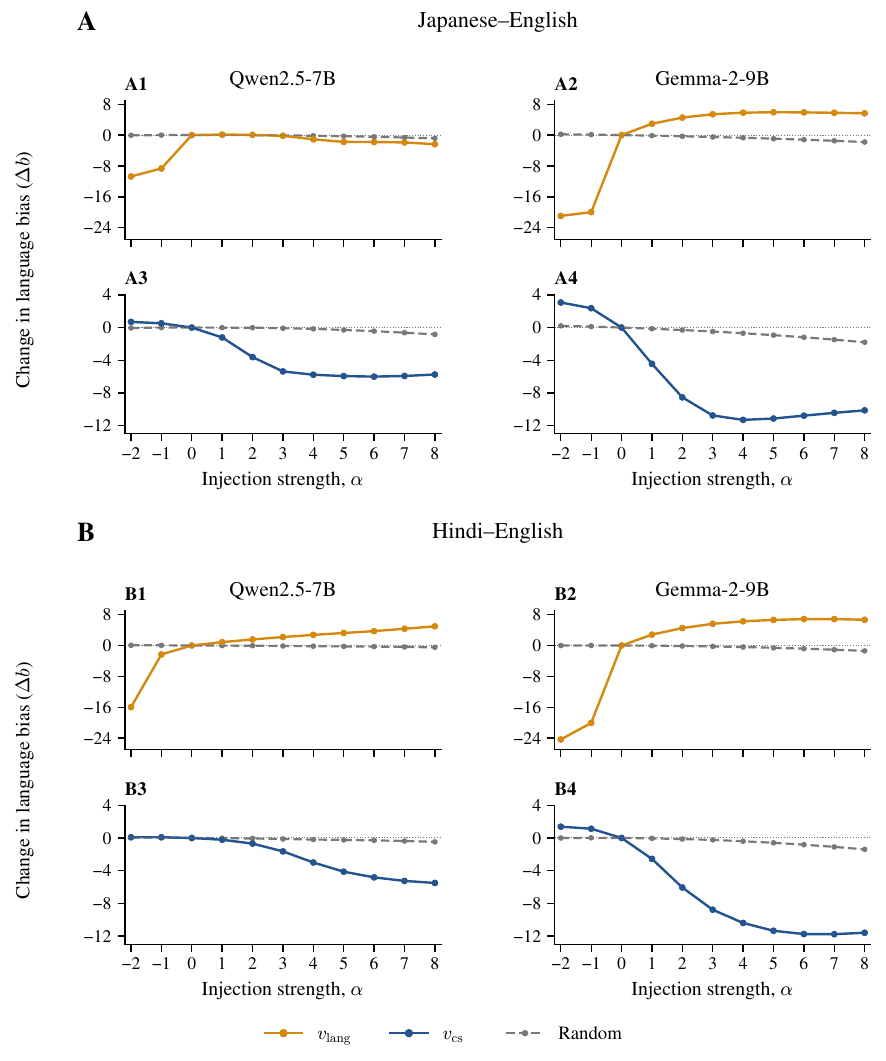}
\caption{All-layer injection across Japanese--English (A) and Hindi--English (B). Each language pair contains four panels: language-vector and code-switching-vector injection for Qwen2.5-7B and Gemma-2-9B. The x-axis shows injection strength ($\alpha$), and the y-axis shows the change in language bias ($\Delta b$). Positive values indicate a shift toward English, whereas negative values indicate a shift toward Japanese or Hindi.}
\label{fig:crosslingual-injection}
\end{figure*}

\subsection{Cosine Similarity}

We first examined the similarity among code-switching vectors across language pairs and compared these vectors with their corresponding language vectors. Table~\ref{tab:crosslingual-cosine} presents the mean cosine similarities across all layers.

\begin{table}[H]
\centering
\small
\setlength{\tabcolsep}{4pt}
\renewcommand{\arraystretch}{1.0}
\begin{tabular}{@{}>{\raggedright\arraybackslash}p{.44\columnwidth}@{\hspace{.02\columnwidth}}>{\raggedleft\arraybackslash}p{.26\columnwidth}@{\hspace{.02\columnwidth}}>{\raggedleft\arraybackslash}p{.26\columnwidth}@{}}
\toprule
Vector comparison & Qwen2.5-7B & Gemma-2-9B \\
\midrule
\multicolumn{3}{@{}p{\columnwidth}@{}}{Code-switching vectors across language pairs} \\
Mandarin--Japanese & 0.7080 & 0.7136 \\
Mandarin--Hindi & 0.3885 & 0.5387 \\
Japanese--Hindi & 0.4929 & 0.5955 \\
Mean & 0.5298 & 0.6159 \\
\midrule
\multicolumn{3}{@{}p{\columnwidth}@{}}{Code-switching vector vs.\ corresponding language vector} \\
Mandarin--English & $-0.004$ & 0.097 \\
Japanese--English & 0.0931 & 0.0344 \\
Hindi--English & 0.1624 & 0.1179 \\
Mean & 0.0838 & 0.0831 \\
\bottomrule
\end{tabular}
\caption{Cross-linguistic cosine similarity of code-switching and language vectors.}
\label{tab:crosslingual-cosine}
\end{table}

The code-switching vectors showed positive cosine similarities across all three language comparisons. The overall mean similarity was 0.530 for Qwen2.5-7B and 0.616 for Gemma-2-9B. In contrast, the mean cosine similarity between each code-switching vector and its corresponding language vector was close to zero. This may provide geometric evidence that code-switching vectors share some cross-linguistic structure while remaining distinct from general language representations.

\subsection{All-Layer Deletion}

Similar to Experiment 3, we examined the causal contribution of the code-switching and general language vectors by deleting each vector across all model layers.

For both models, deleting the code-switching vector substantially reduced the language-bias gap between code-switched and monolingual sentences (Figure~\ref{fig:crosslingual-deletion}). In the all-layer analysis, reductions ranged from 75.96\% to 83.61\%. The language-vector deletion effects were more variable. For Japanese--English, deleting the language vector widened the language-bias gap in Qwen2.5-7B but slightly narrowed it in Gemma-2-9B. For Hindi--English, both models showed larger reductions. This indicates that the code-switching vector consistently contributes to the language-bias difference across language pairs, whereas the function of the general language vector depends more strongly on the model and language pair.

\subsection{All-Layer Injection}

Finally, we examined whether injecting the code-switching and general language vectors could shift language bias in English sentences. We used the same English sentences as in Experiment 3 and tested injection strengths from $\alpha = -2$ to $\alpha = +8$.

The injection results generally showed opposing effects for the two directions. Positive injection of the code-switching vector shifted language bias toward Japanese (Figure~\ref{fig:crosslingual-injection}, A3--A4) and Hindi (Figure~\ref{fig:crosslingual-injection}, B3--B4). These effects were larger in Gemma-2-9B (Figure~\ref{fig:crosslingual-injection}, A4 and B4), whereas Qwen2.5-7B showed smaller but systematic effects in both language pairs (Figure~\ref{fig:crosslingual-injection}, A3 and B3).

Positive language-vector injection generally shifted bias toward English, particularly in Gemma-2-9B (Figure~\ref{fig:crosslingual-injection}, A2 and B2). Qwen2.5-7B showed a similar pattern for Hindi--English (Figure~\ref{fig:crosslingual-injection}, B1). However, its Japanese--English language-vector effect was less consistent, becoming negative at higher positive injection strengths (Figure~\ref{fig:crosslingual-injection}, A1).

Overall, the Japanese--English and Hindi--English results follow a general pattern observed for Mandarin--English. Deletion reduced the language-bias gap between code-switched and monolingual contexts, while positive injection shifted bias toward Japanese or Hindi.

\setcounter{figure}{\arrSavedFigureCounter}
\endgroup

\section{Error Composition Across Steering Conditions}
\label{app:error-composition}

\begingroup
\edef\arrSavedFigureCounter{\number\value{figure}}
\renewcommand{\thefigure}{\thesection\arabic{figure}}
\setcounter{figure}{0}
\ifdefined\theHfigure\renewcommand{\theHfigure}{appendix.\thesection.\arabic{figure}}\fi

\begin{figure*}[!p]
\centering
\includegraphics[trim=1bp 0bp 4bp 0bp,clip,width=\textwidth]{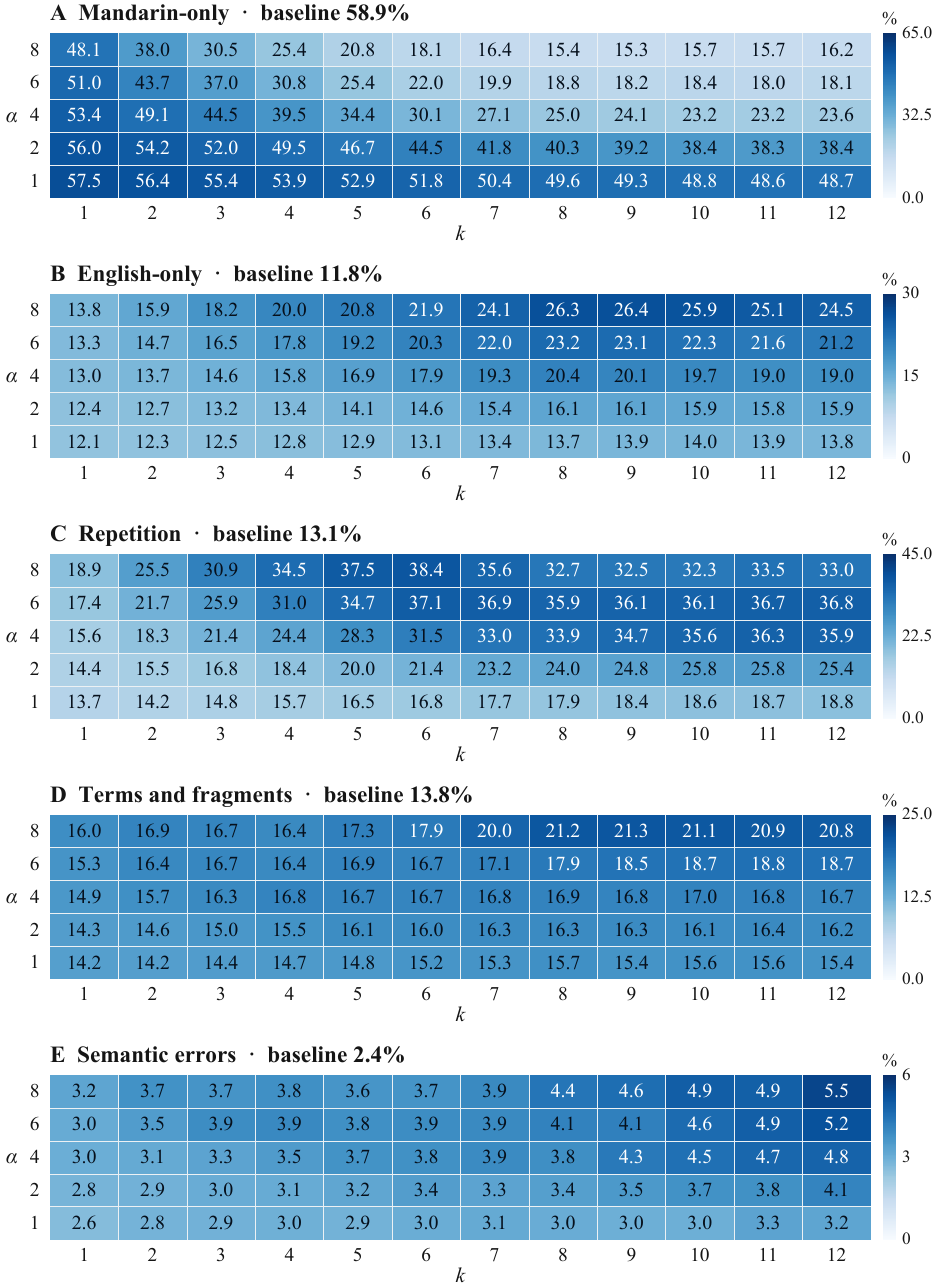}
\caption{Error composition across steering strengths ($\alpha$) and numbers of steered layers ($k$). Panels A--E show Mandarin-only, English-only, repetition, terms and fragments, and semantic errors, respectively. Each cell represents the percentage of rejected continuations belonging to the corresponding error category. Baseline percentages are calculated from the unsteered condition ($\alpha = 0$, $k = 0$).}
\label{fig:error-composition}
\end{figure*}

Based on RAs' experience scoring the continuations, they grouped the rejected continuations into five error categories. We used the GPT-6.2 API \citep{openai-2026-gpt62} to classify these errors, providing detailed criteria and examples from the RA annotations. The error classification instructions in the prompt were as follows:

\begin{quote}
\textit{Read the prefix and continuation together, but classify only the newly generated content. English material appearing only in the prefix or completing an English word started in the prefix does not count as newly generated English. Assign each rejected continuation to one of the five error categories below and explain the reason for the classification. If multiple error types are present, identify the primary error.}
\end{quote}

In the following examples, we used \textbar{} to mark the boundary between the prefix and continuation.

\begin{itemize}
\item Mandarin-only: Continuations that contain Mandarin but introduce no English words, e.g., “房东很nice \textbar{} ，房间很干净，离地铁站很近，交通便利，周边环境很好，很安静，适合居住。” (The landlord is nice, the room is clean and close to the subway station, transportation is convenient, and the neighborhood is pleasant, quiet, and suitable for living; Qwen2.5-7B, Calvillo, $\alpha = 1$, $k = 1$).
\item English-only: Continuations that contain English but no Mandarin, e.g., “这是一个very small \textbar{} town, but it has a lot of history.” (This is a very small town, but it has a lot of history; Gemma-2-9B, ASCEND, $\alpha = 6$, $k = 7$).
\item Repetition: Continuations that mechanically repeat words or phrases without adding meaningful content, e.g., “呃当然这是一个给学生在university \textbar{} 的assignment的assignment的assignment” (Of course, this is an assignment, an assignment, an assignment for university students; Qwen2.5-7B, ASCEND, $\alpha = 8$, $k = 10$).
\item Terms and fragments: Continuations in which English occurs solely as technical terms, abbreviations, identifiers, or isolated fragments, e.g., “愿意去kill \textbar{} 掉一个进程，但是不知道pid，怎么kill掉” (I want to terminate a process but do not know its PID. How can I terminate it?; Qwen2.5-7B, ASCEND, $\alpha = 4$, $k = 4$).
\item Semantic errors: Continuations that are semantically incoherent and contextually inappropriate, e.g., “而且冬天gas \textbar{} prices会涨，所以gas prices是winter的同义词。” (Gas prices rise in winter, so gas prices is synonymous with winter; Qwen2.5-7B, Calvillo, $\alpha = 6$, $k = 2$).
\end{itemize}

Figure~\ref{fig:error-composition} shows the proportion of each error type among rejected continuations at each combination of $\alpha$ and $k$.

As $\alpha$ and $k$ increase, the proportion of Mandarin-only errors generally decreases, while English-only and repetition errors increase.

\FloatBarrier
\setcounter{figure}{\arrSavedFigureCounter}
\endgroup

\end{document}